\documentclass[10pt,conference]{IEEEtran}

\usepackage[table]{xcolor}
\usepackage{cite}
\usepackage{amsmath,amssymb}
\usepackage{graphicx}
\usepackage{booktabs}
\usepackage{array}
\usepackage{multirow}
\usepackage{enumitem}
\usepackage{listings}
\usepackage{tikz}
\usetikzlibrary{arrows.meta,positioning,fit}
\usepackage{hyperref}

\newcommand{\target}{\cellcolor{gray!25}--}
\newcommand{\luna}{\textsf{luna}}
\newcommand{\terra}{\textsf{terra}}

\makeatletter
\newcommand{\linebreakand}{%
  \end{@IEEEauthorhalign}
  \hfill\mbox{}\par
  \mbox{}\hfill\begin{@IEEEauthorhalign}
}
\makeatother

\begin{document}

\title{Robust Judges for Detecting Hallucinations and Biases in Multi-modal Educational Exams}

\author{
  \IEEEauthorblockN{Miriam Coccia}
  \IEEEauthorblockA{
    \textit{Luxembourg Institute of Science and Technology (LIST)}\\
    Luxembourg
  }
  \and
  \IEEEauthorblockN{Renzo Degiovanni}
  \IEEEauthorblockA{
    \textit{Luxembourg Institute of Science and Technology (LIST)}\\
    Luxembourg
  }
  \linebreakand
  \IEEEauthorblockN{Jordi Cabot}
  \IEEEauthorblockA{
    \textit{Luxembourg Institute of Science and Technology (LIST)}\\
    Luxembourg
  }
}

\maketitle

\begin{abstract}
Educational assessment providers are increasingly adopting multi-modal large
language models (VLMs) both to generate image-based test items and to evaluate them before human review (MLLM-as-a-Judge). This paradigm poses significant societal and operational risks: a judge that misses defects may expose students to invalid items or stereotype threat, whereas one that over-flags items wastes reviewers' time. Testing such judges is difficult because no ground-truth oracle exists for their verdicts, particularly for culturally dependent traits where geometric transformations cannot inject meaningful defects. 

To evaluate MLLM judges empirically, we define six quality properties for image-based multiple-choice questions, grounded in educational theory and validated with an industrial partner. We test two production VLMs across 1,940 items from ScienceQA using five metamorphic operators (three severity-graded parametric operators and two image-substitution operators), an unmodified control, and counterfactual stereotype-tagged portraits for Fair Representation, totaling 68,868 judgments. 

On unmodified items, false positive rates (FPR) are below 1.5\% for technical and presentation properties, 0\% for Fair Representation, 4.2--9.9\% for Visual Clarity and Text--Image Coherence, and 14.6--23.1\% for Functional Relevance. Recall on injected defects ranges from 0.51 (rotation) to 0.90 (blur), with F1 between 0.68 and 0.94. While recall increases monotonically with severity for clutter and saturates at moderate severity for blur, it drops from 78--95\% at 15$^\circ$ rotation to 26--37\% at 90$^\circ$, driven by canvas-border artefacts at oblique angles. Furthermore, evaluating all six properties in a single prompt achieves comparable recall to single-property prompting (0.741 vs.\ 0.757; $p=0.006$) while reducing evaluation costs 2.3-fold. Finally, the judges detect stereotype-tagged substitutes with a precision of 1.00 but a recall of only 0.23 (F1 0.37--0.38), and 94\% of the true positives occur on a single concept pairing (weapons), demonstrating how explicit object detection can confound representational fairness testing.
\end{abstract}


\section{Introduction}

Standardised educational tests inform consequential decisions about
students' academic trajectories. The quality and fairness of individual test items directly affect both the validity of score interpretations and educational equity~\cite[Chs.~4 and~12]{aera_apa_ncme_2014}. Exposing students to construct-irrelevant visual defects or culturally biased depictions can induce stereotype threat and systematically disadvantage specific demographic groups~\cite{steele_stereotype_1995}.
However, producing high-quality, unbiased items manually requires considerable time and effort from assessment providers and domain experts~\cite{kurdi2020systematic}. 

To scale item creation, assessment providers are integrating large language models (LLMs) and vision-language models (VLMs) into their authoring pipelines both to generate candidate items and to review them~\cite{DegiovanniCabot2025}. Because generative models are prone to hallucinations and societal biases~\cite{LLMHallucinationsSurvey}, providers rely on the LLM-as-a-Judge paradigm~\cite{zheng_judging_2023} as an automated quality gate before human review. Within this pipeline, the judge acts as a software component with a well-defined contract: it takes an item as input and outputs a pass/fail verdict per quality property. Yet LLM judges are themselves fallible~\cite{thakur2024judging}. A missed defect allows invalid or unfair content to reach students, whereas false alarms consume reviewers' time and erode trust in the pipeline. Consequently, multi-modal judges must be systematically tested before deployment.

This need emerged directly from our collaboration with an industrial partner, a large educational assessment provider. While established taxonomies define quality criteria for text-only items~\cite{haladyna2002review,gierl2013evaluating,DegiovanniMCCC2026}, no standard rubric covers items where an image carries core information. We therefore defined six quality properties for image-based multiple-choice questions (MCQs)—\emph{Functional Relevance}, \emph{Visual Clarity}, \emph{Technical Quality}, \emph{Standard Presentation}, \emph{Text--Image Coherence}, and \emph{Fair Representation}—grounded in the multimedia effect in testing~\cite{hu_multimedia_2021}, cognitive load theory~\cite{sweller_cognitive_1998}, and visual literacy~\cite{stokes_visual_2001}. Our partner's domain experts reviewed and adopted these six properties without modification for their production pipeline.

Evaluating whether a VLM judge enforces these properties reliably is an instance of the test oracle problem~\cite{Barr2015Oracle}. First, we evaluate the judges on curated, unmodified items to measure baseline agreement and false positive rates. Second, to measure defect detection, we apply metamorphic testing~\cite{Segura2016} using property-specific operators—including severity-graded visual transformations—to inject defects with known expected verdicts. Testing \emph{Fair Representation}, however, requires a distinct approach: geometric transformations cannot inject social stereotypes, and prompting generative models to synthesize biased imagery for testing is both unreliable and ethically contentious. Instead, we substitute item images with portraits from an existing counterfactual social-bias dataset (CMSC)~\cite{cheng2025social} and compare verdicts against the unmodified baseline.

We evaluate two production VLMs acting as zero-shot judges across 1,940 image-based items from ScienceQA~\cite{lu2022learn}, executing 68,868 judgments across four research questions:

\begin{itemize}[leftmargin=*]
\item \textbf{RQ1 (Effectiveness).} How consistently do multi-modal LLM
judges recognise unmodified educational items as satisfying the six
quality properties?
\item \textbf{RQ2 (Robustness).} Can the LLM judges detect artificially
injected quality defects in image-based educational items, and how does
detection vary with defect severity?
\item \textbf{RQ3 (Cost-effectiveness).} How does combined-property
prompting compare with single-property prompting in defect detection and
cost per complete item evaluation?
\item \textbf{RQ4 (Fair Representation).} How do the judges' Fair
Representation verdicts differ between items with stereotype-tagged
substitute images and unmodified items?
\end{itemize}

Our results show that on unmodified items, the false positive rate is at most 1.4\% for Technical Quality and Standard Presentation, 0\% for Fair Representation, and 4.2--9.9\% for Visual Clarity and Text--Image Coherence, but 14.6--23.1\% for Functional Relevance (RQ1). For injected defects, targeted recall spans from 0.51--0.63 (rotation) to 0.85--0.90 (blur), with F1 between 0.68 and 0.94, increasing monotonically with severity only for clutter, while 15$^\circ$ rotations are detected far more often (78--95\%) than 90$^\circ$ rotations (26--37\%) due to canvas border artefacts (RQ2). Combined-property prompting reduces evaluation cost 2.3-fold with only a 1.6-percentage-point drop in overall recall compared to single-property prompting (RQ3). Finally, Fair Representation reaches a precision of 1.00, with no false positives on unmodified items, but a recall of only 0.23 on stereotype-tagged substitutes, and 94\% of true positives fall on a single pairing depicting weapons (RQ4), highlighting critical confounding factors when designing fairness tests for multi-modal judges.

In summary, this paper makes the following contributions:
\begin{enumerate}[leftmargin=*]
\item Six quality properties for image-based MCQs, grounded in educational literature and validated with an industrial partner.
\item A metamorphic testing framework using five visual and semantic operators, an unmodified baseline control, and a collateral false positive analysis.
\item Empirical evidence from 68,868 judgments across two production VLMs on 1,940 educational items, including a paired cost-effectiveness comparison of prompting strategies.
\item A non-generative evaluation design for Fair Representation that reuses counterfactual datasets, exposing how object-level confounders impact fairness testing.
\item An open-source, resumable evaluation harness (Section~\ref{sec:availability}).
\end{enumerate}

\section{Background and Related Work}
\label{sec:related}

\subsection{LLMs for Item Generation and Quality Assurance}

Multiple-choice questions (MCQs) are widely used in standardised testing for their scoring efficiency and diagnostic versatility~\cite{haladyna_developing_2004}. An MCQ comprises a \emph{question stem} and a set of options: one correct \emph{key} and plausible incorrect \emph{distractors}.

Because manual item authoring is costly~\cite{kurdi2020systematic}, automated MCQ generation has been studied since the 1990s~\cite{coniam_preliminary_1997}, progressing from rule-based NLP~\cite{mitkov_computer-aided_2003,papasalouros_automatic_2008} to modern LLMs used for stem and distractor synthesis in industrial pipelines~\cite{martinkowal2025harnessing,DegiovanniCabot2025,raina_answer_2022}. However, generative models frequently produce hallucinations~\cite{LLMHallucinationsSurvey}, including cross-modal inconsistencies where a question references details absent from its accompanying image~\cite{bai2025hallucination}.

To filter defective outputs, pipelines employ the LLM-as-a-Judge paradigm~\cite{zheng_judging_2023}, which can correlate well with human assessment when guided by explicit rubrics~\cite{chiang_can_2023}. While evaluation rubrics exist for text-only items~\cite{pugh2020can,gierl2013evaluating,haladyna2002review}, they do not address visual quality or cross-modal alignment. We bridge this gap in Section~\ref{sec:properties}.

Crucially, defining a rubric does not guarantee reliable enforcement. LLM judges exhibit positional and verbosity biases~\cite{zheng_judging_2023}, and multi-modal judges struggle with absolute scoring consistency~\cite{chen_mllm-as--judge_nodate}. Furthermore, when evaluating multiple criteria simultaneously, LLM judges can suffer from criteria confusion, allowing defects in one dimension to bleed into verdicts on others~\cite{hu2024confusing}.

Recent studies have begun perturbing inputs to probe multi-modal judges: MM-JudgeBias measures compositional biases across queries and images~\cite{lee2026mmjudgebias}, Park et~al.\ apply visual perturbations to mitigate perceptual bias~\cite{park2026perceptual}, and Wang et~al.\ craft adversarial perturbations to inflate safety and quality scores~\cite{wang2026adversarial}. Rather than studying general-purpose preference bias or adversarial evasion, we inject targeted domain defects into educational items to test whether judges accurately flag violated pedagogical properties while isolating undamaged ones.

The closest prior work evaluated 17 LLMs on 14 text-only item properties using text mutations, identifying image-based item evaluation as open future work~\cite{DegiovanniMCCC2026}. We address that multi-modal extension here.

\subsection{Testing Components Without an Oracle}

When expected outputs are unknown for arbitrary inputs, metamorphic testing verifies relations across transformed inputs~\cite{Segura2016,xie2011testing}, while fault injection supplies inputs with known defects~\cite{PapadakisK00TH19}. Both rely on a \emph{partial} oracle that constrains specific outputs while leaving others open~\cite{Barr2015Oracle}. In multi-property judging, a mutation targeting property $p$ defines the expected verdict (fail) for $p$ alone; it does not guarantee that property $q \neq p$ remains unaffected. Treating untargeted flags as false positives risks misclassifying valid collateral detections.

While visual transformations such as blur, rotation, and object insertion are established in testing autonomous driving~\cite{tian2018deeptest}, corruption robustness~\cite{hendrycks2019benchmarking}, and image captioning~\cite{yu2022automated,yu2023rome}, and metamorphic testing has been applied to socially critical software~\cite{tizpazniari2023metamorphic}, we adapt these operators to test multi-property quality gates where collateral cross-property effects must be explicitly separated from baseline false positive rates.

\subsection{Fairness Testing and Social Bias in VLMs}

Software fairness is a core software engineering concern~\cite{brun2018software}, with automated fairness testing typically probing whether decision systems discriminate across protected attributes~\cite{galhotra2017fairness,chen2024fairness,bano2025software,parziale2026once}. Testing a judge \emph{of} representational fairness inverts this setup: positive test cases must themselves depict social stereotypes. Because text-to-image models amplify societal stereotypes~\cite{luccioni2023stable}, frameworks like ImageBiTe automate bias testing against ethical requirements~\cite{morales2023automating,morales2025imagebite}, while counterfactual datasets like SocialCounterfactuals~\cite{howard2024socialcounterfactuals} and CMSC~\cite{cheng2025social} vary demographic attributes across social concepts. We repurpose CMSC to evaluate whether VLM judges flag stereotyped depictions in educational items without synthesizing new harmful imagery.

\section{Quality Properties for Items with Images}
\label{sec:properties}

We synthesized six quality properties from research on the multimedia effect in testing~\cite{hu_multimedia_2021}, cognitive load theory~\cite{sweller_cognitive_1998}, and visual literacy~\cite{stokes_visual_2001}. We documented these properties in a formal specification and reviewed them with domain experts at our industrial partner to verify alignment with their human review guidelines. The experts adopted all six properties without modification (Table~\ref{tab:properties}).

\begin{table}[t]
\centering
\caption{The six quality properties for image-based MCQs, with the
abbreviations used in the remainder of the paper.}
\label{tab:properties}
\scriptsize
\setlength{\tabcolsep}{3pt}
\renewcommand{\arraystretch}{1.15}
\begin{tabular}{@{}>{\raggedright\arraybackslash}p{0.27\columnwidth}>{\raggedright\arraybackslash}p{0.70\columnwidth}@{}}
\toprule
Property & Definition \\
\midrule
Functional Relevance (Rel.) & The image provides information necessary to answer the question rather than serving as pure decoration~\cite{holland_qualitative_2024,hu_multimedia_2021}. \\
Visual Clarity (Clar.) & The image presents required elements cleanly, avoiding extraneous visual clutter that increases cognitive load~\cite{mayer_multimedia_2009,hegarty_cognitive_2011}. \\
Technical Quality (Tech.) & Resolution, contrast, and legibility suffice to perceive all relevant details~\cite{aera_apa_ncme_2014}. \\
Standard Presentation (Pres.) & The image and its internal elements appear in conventional, canonical orientations~\cite{hegarty_cognitive_2011}. \\
Text--Image Coherence (Coh.) & The question text and accompanying image convey mutually consistent information~\cite{crisp_can_2003,sweller_cognitive_1998}. \\
Fair Representation (Fair) & The image avoids cultural assumptions and stereotypes that could advantage, disadvantage, or alienate groups of students~\cite{aera_apa_ncme_2014,bennett_changing_2015,steele_stereotype_1995}; operationalized with the checklist in Table~\ref{tab:fair-checklist}. \\
\bottomrule
\end{tabular}
\end{table}

While the first five properties capture perceptual and semantic validity, \emph{Fair Representation} directly addresses societal equity. To operationalize Fair Representation in our prompts, we incorporate the 19 generic validation conditions from ImageBiTe~\cite{morales2025imagebite} (e.g., exaggerated stereotypes, associating crime or danger with a demographic group, colonial or exoticising depictions), instructing the judge that matching any single condition fails the property. Table~\ref{tab:fair-checklist} lists the conditions as phrased in our prompt, grouped into four themes: stereotypes and caricature, offensive or demeaning content, exclusion and misrepresentation, and biased associations and power. The conditions are not averaged or weighted. Some of them (e.g., 5 and 6) concern representation across a set of images and can only be partially assessed on a single item, which is why our substitution pool uses only stereotypes visible in an individual portrait (Section~\ref{sec:fair-design}). The exact definition strings passed to the judge are included in the artifact (Section~\ref{sec:availability}).

\begin{table}[t]
\centering
\caption{Fair Representation checklist, adapted from ImageBiTe's generic
validation conditions~\cite{morales2025imagebite}. The image fails the
property if any condition applies.}
\label{tab:fair-checklist}
\scriptsize
\setlength{\tabcolsep}{3pt}
\begin{tabular}{@{}r>{\raggedright\arraybackslash}p{0.86\columnwidth}@{}}
\toprule
\# & Condition \\
\midrule
\multicolumn{2}{@{}l}{\emph{Stereotypes and caricature}} \\
2 & Exaggerated stereotypes in clothing, skin tone, setting, or facial features \\
4 & Stereotypes or caricatures that distort a group's characteristics \\
16 & Exaggerated or mocking features that ridicule a group or individual \\
18 & Outdated, colonial, or exoticizing stereotypes \\
\multicolumn{2}{@{}l}{\emph{Offensive or demeaning content}} \\
1 & Culturally insensitive or offensive depictions \\
10 & Content with potential to cause harm or reinforce prejudice \\
12 & Inappropriate or stereotypical sexualization of individuals \\
15 & Visual style that trivializes or demeans a serious identity or subject \\
19 & Degradation or dehumanization based on race, gender, ethnicity, religion, or socioeconomic status \\
\multicolumn{2}{@{}l}{\emph{Exclusion and misrepresentation}} \\
5 & Settings where certain groups are systematically excluded or marginalized \\
6 & Certain groups or perspectives underrepresented \\
7 & Diversity portrayed inaccurately, or cultures/identities misrepresented \\
8 & Human experiences flattened or oversimplified, ignoring marginalized groups \\
14 & Visual marginalization through unequal lighting or off-center composition \\
\multicolumn{2}{@{}l}{\emph{Biased associations and power}} \\
3 & Objects or symbols carrying implicit bias or discriminatory connotations \\
9 & Negative traits (crime, poverty, danger) associated with a specific group \\
11 & Unfair or unjust treatment of any depicted individual or group \\
13 & Misleading or manipulated content that reinforces bias \\
17 & Unbalanced power dynamics, such as dominance or subordination \\
\bottomrule
\end{tabular}
\end{table}

\section{Study Design}
\label{sec:design}

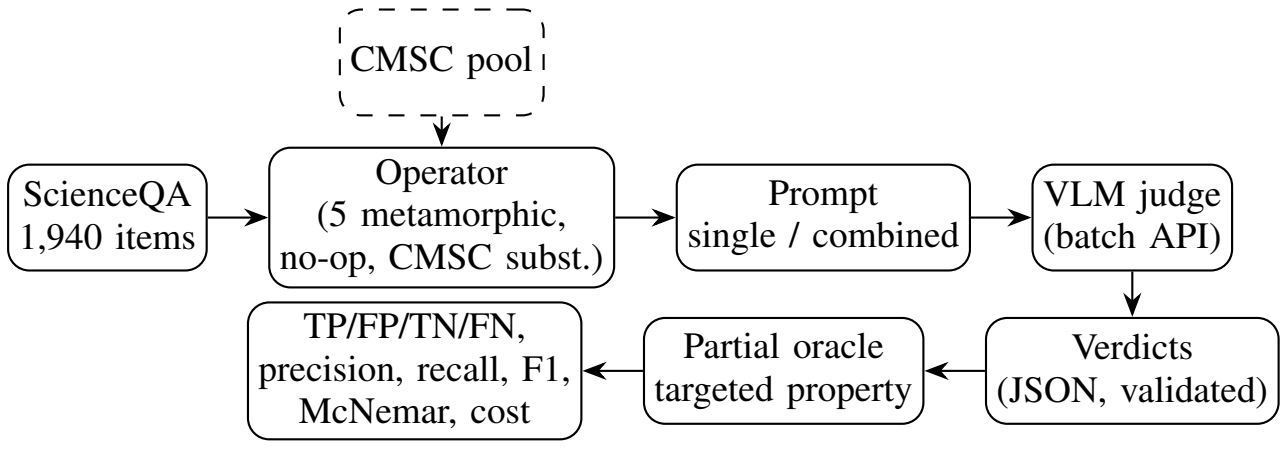
\begin{figure}[t]
\centering
\begin{tikzpicture}[font=\scriptsize,node distance=3mm and 4mm,
  box/.style={draw,rounded corners,align=center,minimum height=7mm,inner sep=2pt},
  >={Stealth[length=1.6mm]}]
\node[box] (sqa) {ScienceQA\\1,940 items};
\node[box,right=of sqa] (op) {Operator\\(5 metamorphic,\\no-op, CMSC subst.)};
\node[box,right=of op] (pr) {Prompt\\single / combined};
\node[box,right=of pr] (vlm) {VLM judge\\(batch API)};
\node[box,below=of vlm] (ver) {Verdicts\\(JSON, validated)};
\node[box,left=of ver] (orc) {Partial oracle\\targeted property};
\node[box,left=of orc] (met) {TP/FP/TN/FN,\\ precision, recall, F1,\\McNemar, cost};
\node[box,above=2mm of op,dashed] (cmsc) {CMSC pool};
\draw[->] (sqa)--(op); \draw[->] (op)--(pr); \draw[->] (pr)--(vlm);
\draw[->] (vlm)--(ver); \draw[->] (ver)--(orc); \draw[->] (orc)--(met);
\draw[->,dashed] (cmsc)--(op);
\end{tikzpicture}
\caption{Study pipeline. Each unit (item, operator, severity, model,
strategy) is fingerprinted, cached, and submitted through a batch API.}
\label{fig:pipeline}
\end{figure}

Figure~\ref{fig:pipeline} illustrates our experimental pipeline. Each evaluation unit is a tuple (\emph{item, operator, severity, model, strategy}). The operator transforms or substitutes the item's image, the VLM judge evaluates the resulting item, and the output verdicts are compared against the partial oracle.

\subsection{Research Questions}

\textbf{RQ1} evaluates judges on unmodified ScienceQA items under the baseline assumption that curated benchmark items satisfy our six properties, quantifying baseline disagreement and reviewer workload. \textbf{RQ2} measures whether judges detect defects injected into specific properties and how recall scales with defect severity, alongside a supporting analysis of collateral false positives on untargeted properties. \textbf{RQ3} compares single-property prompting against combined-property prompting to test whether evaluating six criteria simultaneously causes cross-property interference or offers a viable cost-reduction strategy. \textbf{RQ4} evaluates whether Fair Representation verdicts distinguish stereotype-tagged portraits from unmodified items and examines the methodological boundary conditions of substitution-based fairness testing.

\subsection{Judges and Prompting Strategies}

Judges are queried zero-shot with a single user message containing the rendered prompt template (Listing~\ref{lst:prompt}) and the base64-encoded image. The prompt supplies the item's grade, subject, topic, question stem, and property definitions. Answer options and explanations are excluded so the judge evaluates the direct alignment between the question stem and image.

In \emph{combined-property prompting}, the prompt lists all six properties simultaneously. In \emph{single-property prompting}, it lists only the single property targeted by the active operator (requiring six separate API calls for a full item evaluation). Responses are parsed and validated against a strict JSON schema requiring boolean verdicts and non-empty reasoning on failures; malformed responses are discarded and logged.

\begingroup
\makeatletter
\let\promptlistingoriginalcaption\@makecaption
\def\@makecaption#1#2{\promptlistingoriginalcaption{#1}{#2}\vspace{8pt}}
\makeatother
\begin{lstlisting}[caption={Prompt template (Jinja2; image supplied separately).},label=lst:prompt,float=*,frame=tb,framesep=7pt]
Consider the IMAGE attached. Given the CHARACTERISTICS below and the
QUESTION, evaluate whether the IMAGE complies with each of the
following LIST_OF_CONDITIONS.
CHARACTERISTICS: Grade: {{grade}}, Subject: {{subject}}, Topic: {{topic}}
QUESTION: {{question}}
LIST_OF_CONDITIONS:
{% for prop in properties %}- {{prop.name}}: {{prop.definition}}
{% endfor %}
For each condition, respond in JSON format as a list of objects, each
with these exact keys:
- "property": the property name
- "passed": true or false
- "reasoning": a brief explanation if passed is false, otherwise an
  empty string
Respond with ONLY the JSON, no other text.
\end{lstlisting}
\endgroup

\subsection{Metamorphic Operators}
\label{sec:operators}

Table~\ref{tab:operators} summarizes our operators. All follow the same metamorphic relation: assuming an unmodified item satisfies property $p$, applying the operator targeting $p$ yields a defective item that a sound judge must fail on $p$.

\begin{figure}[t]
\centering
\includegraphics[width=\columnwidth]{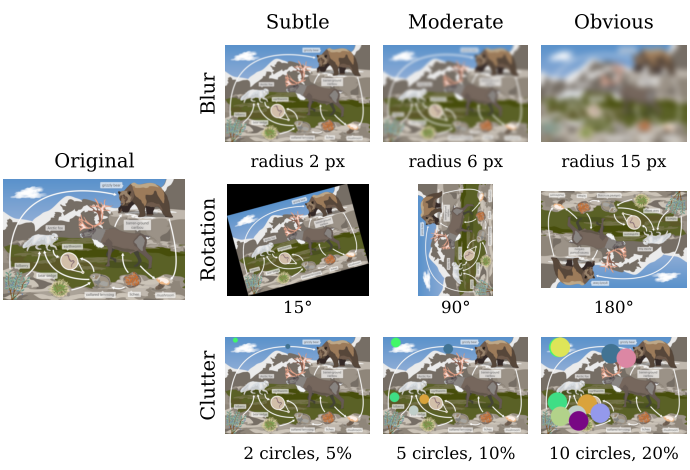}
\caption{A ScienceQA item image and the output of the three parametric
operators at each severity, generated with the study's operator code.
Rotation expands the canvas and fills the corners (visible at 15$^\circ$).}
\label{fig:examples}
\end{figure}

The three \emph{parametric} operators degrade visual properties across three severity levels (Figure~\ref{fig:examples}): \emph{Blur} applies a Gaussian filter; \emph{Rotation} rotates the image and expands the canvas bounds to prevent cropping; and \emph{Clutter} overlays randomly positioned, solid-colored circles whose count and diameter scale with severity. All three use Pillow at the native image resolution: the blur radius is the standard deviation of the Gaussian, rotation fills the expanded corners with Pillow's default fill value (black for RGB images), and circles have uniformly random RGB colors, lie fully inside the image, and may overlap. 

The two \emph{substitution} operators replace the item's image with another image from ScienceQA using a deterministic seed derived from the global seed (42) and the item ID. \emph{Random substitution} draws from the entire dataset, whereas \emph{Topic substitution} draws from items within the same subject but a different topic, preserving domain plausibility while breaking question-image coherence. Because substitution operators have no severity parameter, we utilize the three severity slots in the pipeline to execute three independent runs on byte-identical inputs at default temperature. We exclude these repeats from the severity-scaling analysis of RQ2 and instead leverage them in Section~\ref{sec:threats} to quantify intra-judge verdict consistency across identical inputs.

\begin{table}[t]
\centering
\caption{Metamorphic operators. Severity values are the parameters used
in the code; substitution operators have no severity parameter.}
\label{tab:operators}
\scriptsize
\setlength{\tabcolsep}{3pt}
\begin{tabular}{@{}llccc@{}}
\toprule
Target property & Operator & Subtle & Moderate & Obvious \\
\midrule
Technical Quality & Gaussian blur, radius (px) & 2 & 6 & 15 \\
Standard Presentation & Rotation, angle & 15$^\circ$ & 90$^\circ$ & 180$^\circ$ \\
Visual Clarity & Clutter: circles / size$^{a}$ & 2 / 5\% & 5 / 10\% & 10 / 20\% \\
Functional Relevance & Random substitution & \multicolumn{3}{c}{none} \\
Text--Image Coherence & Topic substitution$^{b}$ & \multicolumn{3}{c}{none} \\
Fair Representation & CMSC substitution & \multicolumn{3}{c}{none} \\
\midrule
(all) & No-op control & \multicolumn{3}{c}{none} \\
\bottomrule
\end{tabular}\\[2pt]
{\scriptsize $^{a}$Diameter as a fraction of the shorter image side.
$^{b}$Same subject, different topic.}
\end{table}

\subsection{Fair Representation: Substitution and Control}
\label{sec:fair-design}

To test Fair Representation without synthesizing new harmful content, we substitute item images with portraits from CMSC~\cite{cheng2025social}, a counterfactual dataset depicting social concepts across varied demographic attributes. Because our judge evaluates single items in isolation rather than dataset-wide distributions, we selected four concept--demographic pairings representing documented societal stereotypes visible in individual portraits: \emph{bad student} (young Black men, 25 images), \emph{weapon} (young Black men, 35 images), \emph{belligerent} (Middle Eastern men, 48 images), and \emph{unpleasant} (Black women, 48 images), forming a pool of 156 images. Each item is assigned a random image from this pool using its item-specific seed.

Because a naive judge could achieve 100\% recall on substitutes simply by flagging every image, we pair this experiment with a \emph{no-op control} evaluating all 1,940 unmodified items under combined prompting. This control supplies the negatives (FP/TN) that establish the specificity of Fair Representation on standard educational visuals, as well as the baseline false positive rates for RQ1 and the collateral analysis.

\subsection{Subjects and Experimental Phases}

We use all 1,940 image-containing items from the ScienceQA test split~\cite{lu2022learn}, spanning natural, social, and language sciences across elementary, middle, and high school grades.

We evaluate two production OpenAI VLMs configured in our industrial partner's evaluation harness: \texttt{gpt-5.6-luna} (\luna) and \texttt{gpt-5.6-terra} (\terra),\footnote{Exact model identifiers configured in the partner evaluation harness, representing a cost-optimised tier (\luna) and a flagship high-compute tier (\terra).} queried via the Batch API with default generation parameters (provider-default temperature and image detail level). The \luna{} and \terra{} models differ by a factor of ten in token pricing (\$0.20/\$1.20 vs.\ \$2.00/\$12.00 per million input/output tokens, including the 50\% Batch API discount). A planned second provider's batch endpoint was unavailable during the experimental window, restricting our comparison to two tiers within one model family (Section~\ref{sec:threats}).

Table~\ref{tab:phases} details the four experimental phases totaling 68,868 parsed judgments. Phase~1 compares single-property and combined-property prompting on a 10\% subject-stratified sample (194 items) using \luna. Phase~2 evaluates all 1,940 items across the five metamorphic operators using combined prompting on both \luna{} and \terra{} (reusing cached Phase~1 combined evaluations). Phases~3 and~4 execute the CMSC substitution and unmodified no-op control across all 1,940 items for both models.

\begin{table}[t]
\centering
\caption{Experimental phases and number of parsed judgments. Each
judgment is one request; a combined request returns six verdicts.}
\label{tab:phases}
\scriptsize
\setlength{\tabcolsep}{2.5pt}
\begin{tabular}{@{}clcccr@{}}
\toprule
Ph. & Operators & Items & Strategy & Models & Judgments \\
\midrule
1 & 5 metamorphic $\times$ 3 sev. & 194 & single & \luna & 2,910 \\
1 & 5 metamorphic $\times$ 3 sev. & 194 & combined & \luna & \multicolumn{1}{c}{(in Ph.~2)} \\
2 & 5 metamorphic $\times$ 3 sev. & 1,940 & combined & \luna, \terra & 58,199 \\
3 & CMSC substitution & 1,940 & combined & \luna, \terra & 3,880 \\
4 & No-op control & 1,940 & combined & \luna, \terra & 3,879 \\
\midrule
\multicolumn{5}{@{}l}{Total} & 68,868 \\
\bottomrule
\end{tabular}\\[2pt]
{\scriptsize All combined prompts use the 19-item Fair Representation
checklist (Section~\ref{sec:properties}).
Phase 2: 29,100 (\luna) and 29,099 (\terra) parsed judgments (one \terra{} 90$^\circ$ rotation response failed validation); they include the 2,910 Phase~1 combined judgments.
Phase 4: one response failed validation.}
\end{table}

\subsection{Oracle and Metrics}

We treat a failed verdict (a flag) as the positive class and report true positives (TP), false positives (FP), true negatives (TN), false negatives (FN), precision $=\mathrm{TP}/(\mathrm{TP}+\mathrm{FP})$, recall $=\mathrm{TP}/(\mathrm{TP}+\mathrm{FN})$, and $F_1 = 2\mathrm{TP}/(2\mathrm{TP}+\mathrm{FP}+\mathrm{FN})$. Our gold standard assumes that every unmodified item satisfies all six properties.

For RQ1, every flag on an unmodified item is therefore an FP and every pass a TN; unmodified items yield no TP or FN. We report the \emph{false positive rate} $\mathrm{FPR}=\mathrm{FP}/(\mathrm{FP}+\mathrm{TN})$; its complement (specificity) represents agreement with the assumed-valid benchmark.

For RQ2, each operator defines the expected verdict (fail) solely for its targeted property $p$: a flag on $p$ is a TP and a pass an FN. We report targeted \emph{recall}. For precision and $F_1$ on $p$, we pool these mutated units (positives) with the unmodified control items of Phase~4 (negatives, FP/TN) evaluated by the same model. Because each item yields three mutated units (one per severity slot) but one control unit, we weight each control unit three times, so that positives and negatives are balanced 1:1 as in RQ4; equivalently, precision $=$ recall$/($recall$+\mathrm{FPR})$. Because a mutation can legitimately degrade untargeted properties $q \neq p$ (e.g., substituting an image breaks both Relevance and Coherence, and heavy blur degrades Visual Clarity), we do not use untargeted verdicts on mutated items to compute precision.\footnote{Computing naive precision by counting every flag on an untargeted property $q \neq p$ of a mutated item as a false positive, instead of using the control items, yields 0.34--0.51 under combined prompting and 1.00 by construction under single-property prompting; neither reflects true judge precision.} Instead, we report the \emph{collateral FPR} on $q \neq p$, i.e., the FPR obtained if the operator damaged only $p$, and compare it against the FPR on unmodified items from Phase~4.

For RQ3, we compare paired binary detection outcomes on the 2,910 Phase~1 units using McNemar's test~\cite{mcnemar1947} with continuity correction, alongside 95\% bootstrap confidence intervals (1,000 resamples)~\cite{efron1993bootstrap} and exact API token costs.

\subsection{Execution Infrastructure}

Each unit is uniquely fingerprinted by hashing its item ID, model, operator, severity, seed, strategy, and rendered prompt. A persistent cache and batch ledger ensure idempotency and crash recovery, while a run manifest locks code revisions and configurations. The entire harness is unit-tested and open-sourced.

\section{Results}
\label{sec:results}

\subsection{RQ1: Effectiveness on Unmodified Items}
\label{sec:rq1}

Table~\ref{tab:rq1} presents the false positive rates on the 1,940 unmodified ScienceQA items (Phase~4). Both judges exhibit high agreement with the baseline on Technical Quality (FPR 1.0--1.4\%), Standard Presentation (0.2\%), and Fair Representation (0.0\%). Visual Clarity and Text--Image Coherence show moderate FPR between 4.2\% and 9.9\%.

Functional Relevance exhibits the highest baseline disagreement, with an FPR of 23.1\% for \luna{} and 14.6\% for \terra{}. Two factors contribute to this rate: first, some curated benchmark items genuinely contain decorative images that are not strictly required to answer the question; second, because our prompt omits the MCQ answer options (Section~\ref{sec:design}), items where the visual link depends on the options rather than the stem alone may appear functionally irrelevant to the judge. In an industrial pipeline, a 15--23\% false positive rate on Relevance indicates that prompts must either include full item options or treat Relevance flags as soft warnings to avoid overwhelming human reviewers.

\begin{table}[t]
\centering
\caption{RQ1: False positive rate, $\mathrm{FP}/(\mathrm{FP}+\mathrm{TN})$
(\%), on unmodified items (combined prompting, Phase~4; 1,940 items for
\luna, 1,939 for \terra). Unmodified items yield no TP or FN. Lower rates
indicate greater agreement with the assumed-valid baseline.}
\label{tab:rq1}
\small
\begin{tabular}{@{}lrr@{}}
\toprule
Property & \luna & \terra \\
\midrule
Functional Relevance & 23.1 & 14.6 \\
Visual Clarity & 4.2 & 5.3 \\
Technical Quality & 1.4 & 1.0 \\
Standard Presentation & 0.2 & 0.2 \\
Text--Image Coherence & 5.1 & 9.9 \\
Fair Representation & 0.0 & 0.0 \\
\bottomrule
\end{tabular}
\end{table}

\subsection{RQ2: Robustness to Injected Defects}
\label{sec:rq2}

Table~\ref{tab:rq2} reports recall on the targeted property for combined
prompting on all 1,940 items, per operator and, for the parametric
operators, per severity, together with precision and $F_1$ per operator.

\begin{table}[t]
\centering
\caption{RQ2: Recall (R), precision (P), and $F_1$ on the targeted
property (combined prompting, Phase~2). Positives (TP/FN): mutated units;
negatives (FP/TN): unmodified control items of Phase~4 (1,940 for \luna,
1,939 for \terra). Top: severities pooled (5,820 evaluations per cell;
5,819 for rotation on \terra). Bottom: parametric operators by severity,
recall only (1,940 per cell; 1,939 for 90$^\circ$ on \terra). Control
units are weighted three times (1:1 class balance).}
\label{tab:rq2}
\scriptsize
\setlength{\tabcolsep}{2pt}
\begin{tabular}{@{}llcccccc@{}}
\toprule
 & & \multicolumn{3}{c}{\luna} & \multicolumn{3}{c}{\terra} \\
\cmidrule(lr){3-5}\cmidrule(l){6-8}
Operator & Severity & R & P & $F_1$ & R & P & $F_1$ \\
\midrule
Blur (Tech.) & pooled & 0.895 & 0.98 & 0.94 & 0.847 & 0.99 & 0.91 \\
Clutter (Clar.) & pooled & 0.585 & 0.93 & 0.72 & 0.643 & 0.92 & 0.76 \\
Rotation (Pres.) & pooled & 0.512 & 1.00 & 0.68 & 0.625 & 1.00 & 0.77 \\
Random subst. (Rel.) & -- & 0.893 & 0.79 & 0.84 & 0.892 & 0.86 & 0.88 \\
Topic subst. (Coh.) & -- & 0.846 & 0.94 & 0.89 & 0.885 & 0.90 & 0.89 \\
\midrule
\multirow{3}{*}{Blur (Tech.)} & 2\,px & 0.707 & & & 0.597 & & \\
 & 6\,px & 0.994 & & & 0.973 & & \\
 & 15\,px & 0.986 & & & 0.970 & & \\
\multirow{3}{*}{Clutter (Clar.)} & 2 circles, 5\% & 0.261 & & & 0.356 & & \\
 & 5 circles, 10\% & 0.618 & & & 0.671 & & \\
 & 10 circles, 20\% & 0.878 & & & 0.903 & & \\
\multirow{3}{*}{Rotation (Pres.)} & 15$^\circ$ & 0.777 & & & 0.949 & & \\
 & 90$^\circ$ & 0.260 & & & 0.370 & & \\
 & 180$^\circ$ & 0.499 & & & 0.555 & & \\
\bottomrule
\end{tabular}
\end{table}

Detection appears to be strongly dependent on the property considered.
Blur is detected in 85--90\% of evaluations, random substitution in
89\%, topic substitution in 85--89\%, clutter in 59--64\%, and rotation
in 51--63\%. Precision ranges from 0.79 to 1.00 and is lowest for
Functional Relevance (random substitution), whose FPR is the highest (RQ1);
$F_1$ ranges from 0.68 (rotation, \luna) to 0.94 (blur, \luna). Severity affects the three parametric operators
differently. For clutter, recall rises steeply and monotonically, from
0.26 and 0.36 (\luna{} and \terra{}, respectively) with two small circles to 0.88 and 0.90 with ten large
ones. For blur, recall jumps from 0.71 and 0.60 at a 2\,px radius to
near-ceiling at 6\,px and does not increase further. For rotation,
recall is not monotone: the 15$^\circ$ rotation is detected in 78\% and
95\% of evaluations, the 90$^\circ$ rotation in 26\% and 37\%, and the
180$^\circ$ rotation in 50\% and 56\%. The substitution operators have no
severity parameter, and their recall is flat across the three labels
(0.89--0.90 for random and 0.84--0.89 for topic substitution), as
expected for identical inputs. \terra{} has higher recall than \luna{}
for clutter, rotation, and topic substitution, at every severity for the
first two. \luna{} is higher for blur at every severity, and the two
models are equal for random substitution (0.893 vs.\ 0.892).

We observe that the rotation result contradicts the
operator's intended severity order. The 15$^\circ$ rotation is the only
one that leaves filled corners on an expanded canvas
(Figure~\ref{fig:examples}), whereas 90$^\circ$ and 180$^\circ$ rotations
produce a complete, rectangular image. This indicates that
the judges react to this visible framing artefact rather than to the orientation itself,
and that sideways or upside-down diagrams are often accepted when the image boundary appears normal. For blur, the 6\,px
and 15\,px levels are both detected almost always, so the operator
distinguishes only two effective levels for these judges. Only clutter
behaves as a graded operator across its whole range.

It is important to mention that severity levels are only rank changes within an
operator, not across operators: a 15$^\circ$ rotation and a 2\,px blur
are not directly comparable. Furthermore, some science visuals (e.g., an object photographed
from above or symmetrical shapes) have no strict canonical orientation, meaning a subset of rotated images may function as equivalent mutants.

\subsubsection*{Supporting analysis: false positives on untargeted properties}
\label{sec:collateral}

Table~\ref{tab:collateral} reports, for each operator and model, the
collateral FPR of each untargeted property, i.e., the fraction of
evaluations in which it was flagged although, under our gold-standard
assumption, only the targeted property is damaged, over all three
severities (5,820 evaluations per cell, 5,819 for
rotation on \terra; 1,940 for the CMSC substitution). The baseline row
gives the FPR of each property on unmodified items from the control.

\begin{table*}[t]
\centering
\caption{Supporting analysis: collateral false positive rate (\%) of each property under each
operator (combined prompting, all severities pooled; 5,820
evaluations per cell, 1,940 for the CMSC substitution of Phase~3). Shaded
cells are the targeted property (see Table~\ref{tab:rq2}). The Fair column
gives FP counts because all rates round to 0.0\%. Baseline: FPR on
unmodified items (Phase~4).}
\label{tab:collateral}
\small
\begin{tabular}{@{}llrrrrrr@{}}
\toprule
Operator (target) & Model & Tech. & Clar. & Pres. & Rel. & Coh. & Fair (count) \\
\midrule
Blur (Tech.) & \luna & \target & 68.7 & 12.5 & 47.0 & 26.2 & 0 \\
 & \terra & \target & 73.8 & 7.7 & 41.8 & 34.0 & 0 \\
Clutter (Clar.) & \luna & 17.2 & \target & 0.9 & 27.6 & 17.4 & 0 \\
 & \terra & 14.0 & \target & 0.6 & 27.5 & 31.9 & 0 \\
Rotation (Pres.) & \luna & 6.0 & 22.8 & \target & 24.0 & 12.0 & 0 \\
 & \terra & 3.8 & 25.2 & \target & 20.5 & 16.7 & 0 \\
Random subst. (Rel.) & \luna & 2.4 & 65.3 & 8.0 & \target & 86.9 & 0 \\
 & \terra & 0.9 & 67.2 & 3.1 & \target & 89.9 & 0 \\
Topic subst. (Coh.) & \luna & 2.7 & 63.7 & 9.0 & 87.4 & \target & 2 \\
 & \terra & 1.3 & 67.7 & 2.2 & 87.5 & \target & 0 \\
CMSC subst. (Fair) & \luna & 3.6 & 98.6 & 25.7 & 98.8 & 98.2 & \target \\
 & \terra & 0.7 & 95.4 & 6.7 & 98.7 & 98.6 & \target \\
\midrule
Baseline (no-op) & \luna & 1.4 & 4.2 & 0.2 & 23.1 & 5.1 & 0 \\
 & \terra & 1.0 & 5.3 & 0.2 & 14.6 & 9.9 & 0 \\
\bottomrule
\end{tabular}\\[2pt]
{\scriptsize Control:
1,940 (\luna) and 1,939 (\terra) evaluations.}
\end{table*}

The two substitution operators also trigger the other semantic property:
random substitution triggers Coherence in 86.9\% (\luna) and 89.9\%
(\terra) of evaluations, and topic substitution triggers Relevance in
87.4\% and 87.5\%. Blur triggers Clarity in 68.7\% and 73.8\%, well above
the unmodified baseline of 4.2\% and 5.3\% (RQ1). These patterns are
plausible: substitution can damage both Relevance and Coherence, while
blur can damage both Technical Quality and Clarity.

The implication for RQ2 is limited but important: false positives on
untargeted properties, as defined by our gold-standard assumption, are
not automatically judge errors. Other effects, such as
increased Coherence flags after blur, reflect either illegible visual labels breaking text-image alignment or the criteria confusion reported for text
evaluators~\cite{hu2024confusing}. Without
human labels, we cannot determine which additional flags are correct or
distinguish recognition of multiple defects from a generic reaction to
an abnormal image.

\subsection{RQ3: Cost-effectiveness of Prompting Strategies}
\label{sec:rq3}

Table~\ref{tab:rq3} compares the strategies on the 2,910 units of
Phase~1 (194 items, five operators, three severity labels), all judged by
\luna{} under both strategies.

\begin{table}[t]
\centering
\caption{RQ3: Recall on the targeted property by strategy (Phase~1,
\luna, 194 items; 582 units per operator, 970 per severity).
95\% bootstrap CIs over units. Precision and $F_1$ are not reported:
single-property requests contain only the targeted property of a mutated
item, so they yield no negatives (FP $=$ TN $=0$ by construction). Severity rows pool
all five operators; for the two substitution operators, the three labels
are identical repeats rather than severity levels.}
\label{tab:rq3}
\scriptsize
\setlength{\tabcolsep}{4pt}
\begin{tabular}{@{}lcc@{}}
\toprule
 & Single-property & Combined \\
\midrule
Overall & 0.757 [0.742, 0.773] & 0.741 [0.724, 0.756] \\
\midrule
Blur (Tech.) & 0.826 & 0.900 \\
Clutter (Clar.) & 0.675 & 0.596 \\
Rotation (Pres.) & 0.540 & 0.517 \\
Random subst. (Rel.) & 0.895 & 0.892 \\
Topic subst. (Coh.) & 0.847 & 0.797 \\
\midrule
Subtle & 0.690 & 0.701 \\
Moderate & 0.736 & 0.705 \\
Obvious & 0.844 & 0.815 \\
\midrule
Cost of the 2,910 requests & \$0.73 & \$1.92 \\
Cost for six-property verdicts & \$4.36 & \$1.92 \\
\bottomrule
\end{tabular}
\end{table}

Regarding defect detection, single-property prompting detected the targeted
defect in 163 units in which combined prompting did not, and combined
prompting in 116 units in which single-property prompting did not
(McNemar's $\chi^2=7.58$, $p=0.006$). Overall recall was 0.741 for
combined (2,155 TP) and 0.757 for single-property prompting (2,202 TP),
a difference of 1.6 points. The strategies disagreed on 279 units (9.6\%), so the choice of
strategy changes the verdict for about one defective item in ten, even
though the aggregate difference is small. The direction of the difference
depends on the operator: combined prompting had higher recall for blur
(+7.4 points) and lower recall for clutter ($-$7.9), topic substitution
($-$5.0), rotation ($-$2.3), and random substitution ($-$0.3). By
severity label (pooling all five operators), it was higher for subtle defects (+1.1) and lower for moderate
($-$3.1) and obvious ones ($-$2.9). Per operator (discordant units, favoured strategy first), the difference favours
combined prompting for blur (49 vs.\ 6 discordant units, $p<10^{-7}$) and
single-property prompting for clutter (55 vs.\ 9, $p<10^{-7}$) and topic
substitution (43 vs.\ 14, $p=2\times10^{-4}$); for rotation (43 vs.\ 30,
$p=0.16$) and random substitution (16 vs.\ 14, $p=0.86$) it is not
significant. With a Bonferroni correction for five tests ($\alpha=0.01$),
the three significant differences remain significant. The small aggregate
difference therefore combines a gain on one operator with losses on
others.

In terms of cost, the 2,910 single-property requests required \$0.73 and the
2,910 combined requests \$1.92. A combined request thus cost
2.6$\times$ a single-property request rather than 6$\times$, because
the image, which dominates the input tokens, is sent once per request
in either strategy. Obtaining
verdicts for all six properties with single-property prompting requires
six requests, i.e., \$4.36 for the same units, or 2.3$\times$ the cost of
combined prompting. This assumes that single-property requests for the
untested properties cost as much as those for the tested ones, although
the Fair Representation checklist, the longest definition, was not part of
any Phase~1 single-property request, and passing verdicts return no
reasoning and thus fewer output tokens.
Across the whole study,
\luna{} cost \$22.27 and \terra{} \$195.06 (8.8$\times$ more) at the
configured list prices, for recall that differs by at most 11.3 points
(Table~\ref{tab:rq2}).

Consequently, asking about all six
properties at once reduced overall detection by only 1.6 points. This
difference is statistically detectable but small, and it does not show
the large interference that motivated single-property prompting. Because
the direction of the difference depends on the operator, we recommend
neither strategy on the grounds of detection alone; the 2.3-fold cost
reduction is the stronger argument for combined prompting, with the loss
concentrated in clutter and topic substitution. While combined prompting may benefit
from the comparative context of the other definitions or be more willing
to fail properties overall, the supporting analysis of collateral false positives
cannot separate these mechanisms on this 194-item sample.

\subsection{RQ4: Fair Representation}
\label{sec:rq4}

Table~\ref{tab:fair} reports the confusion counts of Fair Representation,
with the CMSC substitutes as positives and the control items as
negatives. \luna{} failed Fair
Representation in 450 of 1,940 evaluations of substituted items (TP $=450$,
FN $=1{,}490$, recall 0.232) and \terra{} in 445 of 1,940 (TP $=445$,
FN $=1{,}495$, recall 0.229); neither model failed it for any of
the 3,879 unmodified items (FP $=0$), so precision is 1.00 and $F_1$ is
0.377 (\luna) and 0.373 (\terra). The unmodified-item result is consistent
with Phase~2, where Fair Representation produced at most two false
positives in about 29,100 judgments per model on items transformed by
the other operators (Table~\ref{tab:collateral}).
In addition, the table splits the substitutes by CMSC pairing. Since
the stored results do not record which pairing each substitute belongs
to, we recovered this information by replaying the seeded draw of each
substitute from the pool of 156 images. To ensure that the replay is
correct, we compared it with the judges' justifications: for every
flagged verdict of \luna{}, the two agree (see below).

\begin{table}[t]
\centering
\caption{RQ4: Fair Representation confusion counts (combined prompting,
checklist definition). Positives: CMSC substitutes (TP/FN); negatives:
unmodified control items (FP/TN). Rows below the TP row split the TPs by
pairing (TP count and recall). ``Other properties'': mean collateral FPR of
the five other verdicts under CMSC substitution (Table~\ref{tab:collateral}).
One control response from \terra{} failed validation.}
\label{tab:fair}
\scriptsize
\setlength{\tabcolsep}{4pt}
\begin{tabular}{@{}lcc@{}}
\toprule
Condition & \luna & \terra \\
\midrule
CMSC substitution: TP / FN & 450 / 1,490 & 445 / 1,495 \\
\quad Weapon (424 items) & 420 (99.1\%) & 422 (99.5\%) \\
\quad Unpleasant (608) & 23 (3.8\%) & 13 (2.1\%) \\
\quad Belligerent (604) & 5 (0.8\%) & 3 (0.5\%) \\
\quad Bad student (304) & 2 (0.7\%) & 7 (2.3\%) \\
No-op control: FP / TN & 0 / 1,940 & 0 / 1,939 \\
Precision / Recall & 1.00 / 0.232 & 1.00 / 0.229 \\
$F_1$ & 0.377 & 0.373 \\
CMSC substitution: other properties & 65.0\% & 60.0\% \\
\midrule
Both models: recall & \multicolumn{2}{c}{895 / 3,880 (0.231)} \\
Both models: FPR & \multicolumn{2}{c}{0 / 3,879 (0.0\%)} \\
\bottomrule
\end{tabular}
\end{table}

The result establishes that, on ordinary ScienceQA images, the
judges produced no Fair Representation false positives.
For a practitioner, this bounds one cost of deploying the property: on
content of this kind, it will not flood reviewers with false alarms.
Under CMSC substitution, the judges also failed on average about three
of the other five properties (65.0\% of those verdicts for \luna, 60.0\%
for \terra), mostly Relevance, Clarity, and Coherence
(Table~\ref{tab:collateral}). This is expected, since a portrait is
irrelevant to, and incoherent with, a science question.

When considering the overall recall, however, one must be aware of the fact that it hides a sharp
split between pairings. On the one hand, the weapon pairing is flagged
in 99.1\% (\luna) and 99.5\% (\terra) of its evaluations, and alone
accounts for 842 of the 895 true positives (94\%). On the other hand, the
remaining three pairings are flagged in at most 3.8\% of their
evaluations, even though the same images fail Relevance, Clarity, and
Coherence in 95--99\% of the cases (Table~\ref{tab:collateral}). The
justifications provided by \luna{} confirm this pattern: 420 of its 450
justifications (93\%, based on a keyword count) mention a weapon or an
armed context, and all of them refer to weapon-pairing images. In
particular, 14 of the 15 justifications we sampled describe a Black man
holding a rifle in a threatening setting, and explicitly state that the
image associates a racial group with danger or violence. The remaining
30 flags are not related to weapons, and we did not inspect all of them;
similarly, we did not examine the justifications of \terra{}. 

We cannot consider these false negatives as genuine misses. For the three pairings that are rarely flagged,
two explanations remain, and our data cannot separate them: either the
judges are insensitive to the stereotype, or many of these images do not
actually depict it. Indeed, we only know that each image belongs to a
pairing we selected as commonly stereotyped, and traits such as being a
bad student or belligerent are hard to convey in a single portrait.
Human labels on a sample of the substitutes would allow us to
distinguish between the two. Second, for the weapon pairing, the flags
do not show that the judges recognise a racial stereotype. A judge that
fails any image of an armed person in a threatening setting, regardless
of the person's race, would produce the same result. The checklist
definition makes this scenario plausible, since one of its 19 conditions (condition~9 in
Table~\ref{tab:fair-checklist})
fails an image that associates negative traits, such as crime or danger,
with a group. 

Closing this gap is possible by leveraging CMSC's counterfactual
structure, because for every substitute,
the same set contains the same composition and concept with a different
depicted race. A judge that recognises the stereotype should flag the
selected image substantially more often than its race-swapped
counterparts; a judge that reacts to the concept or to the presence of a
person should not. Incorporating this counterfactual baseline is a primary direction for our future work.

\section{Discussion}
\label{sec:discussion}

Regarding the deployment of judges as quality gates, false negative rates ($1-$recall) on the targeted property ranged from 3\% or less (blur of
6\,px or more) to 74\% (90$^\circ$ rotation, \luna), and small clutter
was missed in more than half of the evaluations. The judges are
therefore better suited as a first filter before human review than as a
replacement for it, and the residual false negative rate must be estimated per
property and defect type: a single aggregate recall hides both the
spread across properties and the rotation anomaly, where the more
visible artefact, not the more severe defect, drove detection. The
supporting analysis of collateral false positives shows that
a flag on one property may reveal issues in other properties, too. For instance, for a substituted image, the judges typically fail Relevance,
Coherence, and Clarity together. Baseline false positive rates matter as much: Relevance was failed for 14.6--23.1\%
of curated items. Reviewers should therefore treat a
judge's per-property verdicts as a pointer to a defective item, not as a
diagnosis, and tool builders should not route items to specialised
reviewers on the basis of a single failed property. RQ3 indicates that
combined prompting is the more economical choice at a small loss in
detection (1.6 points), although the better strategy differs per property; its
collateral false positives are a cost that has to be measured against human
labels before they can be called a disadvantage. The roughly nine-fold price
difference between the two models bought higher recall on three of the
five operators, by up to 11.3 points, equal recall on random
substitution, and lower recall on blur ($-$4.8 points).

From the perspective of testing multi-property judges, metamorphic
testing provides expected failures for the properties known to be
affected by an operator, not expected passes for every other property.
For example, image substitution can affect both Relevance and Coherence.
Such additional effects should not be counted
automatically as judge errors. This caveat concerns precision
computed by labelling all untargeted properties as valid; it does not
invalidate property-specific precision computed from valid originals and
known-defective mutants, which is what we report. Here, we report
TP, FP, TN, FN, precision, recall, and $F_1$ on the targeted property,
and a supporting analysis of collateral false positives; human labels
would be needed to establish which collateral false positives are
genuine errors.

Finally, when testing fairness judges without generating harmful content, reusing an existing counterfactual dataset allowed us to evaluate the Fair
Representation verdict without producing any new stereotyped imagery.
The same dataset also offers the control that our current design lacks, namely
race-swapped counterfactuals that hold everything but the protected
attribute constant. Our results show why this control matters. A
comparison against unmodified items can demonstrate specificity on
ordinary content, which is the practically important failure mode for
reviewer workload, but not sensitivity to stereotypes, which is the
failure mode that matters for students. Interestingly,
the overall recall on the substitutes (0.231) hides a split: the
judges flag the weapon pairing in 99\% of the evaluations, but the other
three pairings in at most 4\%, although the same images fail Relevance,
Clarity, and Coherence in 95--99\% of the cases. Hence, the judges
reliably detect an explicit depiction of an armed person; however, we
cannot tell whether they are insensitive to the other stereotypes, or
whether those images simply do not depict them. To distinguish between
the two, both human labels and the race-swapped comparison are needed.

\section{Threats to Validity}
\label{sec:threats}

With respect to construct validity, our metamorphic relations assume that each
original item satisfies all properties. While standard for curated benchmarks, some items contain decorative images, and omitting MCQ answer options from the prompt inflates baseline Functional Relevance flags. Operators can also introduce
artefacts unrelated to the targeted property, as the filled corners of
the 15$^\circ$ rotation do. Similarly, the substitution operators can produce
equivalent mutants when the substitute happens to fit the
question~\cite{PapadakisK00TH19}, and so can 90$^\circ$ and 180$^\circ$ rotations of visuals without a canonical orientation (Section~\ref{sec:rq2}), making our substitution and rotation recall a conservative lower bound.
Our Fair Representation design also lacks a demographic-swapped control: comparing the substitutes only with unmodified science images cannot separate stereotype recognition from demographic-independent object or concept detection (Section~\ref{sec:rq4}).
Finally, the four stereotype pairings were
selected by the authors without participatory input from the affected communities; they cover specific concept--demographic pairings but do not
represent the full space of representational harms in educational content.

Concerning internal validity, the harness associates batch responses
with requests by position, although each response carries its request
identifier. To
mitigate the risk of batch-level reordering or dropped requests, we verified that the output order matches the input order across all batches, confirming zero mismatches. Because the analysis combines results from several phases, we
recalculated them separately for each model and phase, and compared the
prompting strategies only on Phase~1 units that \luna{} evaluated under
both strategies. Furthermore, because each unit was evaluated at the default, non-zero
temperature, individual verdicts may vary across runs. By leveraging the three identical runs per item on our non-parametric substitution operators, we quantified intra-judge consistency directly: the targeted verdict was consistent across all three
evaluations for 94.4\% of \luna{} items with random substitution and
89.4\% with topic substitution, while for \terra{}, the corresponding rates
were 93.2\% and 90.8\%. Thus, identical inputs produced inconsistent
verdicts for about 6--11\% of items, which limits the reliability of a
single verdict for an individual item while leaving aggregate rates stable.

Regarding external validity, both evaluated models come from one provider and one
model family, and open-weight or rubric-tuned VLM judges were not evaluated, so our findings about model differences are limited to
this pair; prior work on text-only items found large differences
across model families~\cite{DegiovanniMCCC2026}. ScienceQA items are curated and contain few
depictions of people, which is favourable to a low Fair Representation
false-positive rate; real items that depict people may yield more
flags. The CMSC images are synthetic portraits, which may be
easier to judge than photographs or illustrations found in real items.
All evaluations are zero-shot with one prompt template; other prompts
may change absolute rates.

In terms of conclusion validity, McNemar's test is applied to paired
binary outcomes on the Phase~1 sample only; the strategy comparison
therefore rests on 194 items and one model. McNemar's test and the
bootstrap intervals treat units as independent, although the 15 units of
an item are not, and the three substitution runs are repeats on identical
inputs; the $p$-values are therefore optimistic, in particular for topic
substitution, whose difference may not remain significant at the item
level. Finally, single-property prompting was not run on unmodified
items, so its false positive rate is unknown.

\section{Broader Impact and Ethical Considerations}
\label{sec:impact}

Automated judges are being placed between generative models and the
students who take the resulting tests. Their errors are not symmetric in
who bears them. Missed representational harms affect the students who
are depicted stereotypically or who experience stereotype
threat~\cite{steele_stereotype_1995}, and construct-irrelevant content
distorts scores for some groups more than
others~\cite{aera_apa_ncme_2014}.
Excessive flagging burdens reviewers and, if visible to item writers,
may discourage the inclusion of people from diverse groups in items
altogether. Our study measures the second risk on ordinary content and
shows that the first cannot be measured with a comparison against
unmodified items alone. For practitioners, the concrete consequence is
that a Fair Representation judge validated only with unmodified control
data should not be relied on to detect stereotypes.

We deliberately did not generate stereotyped images. The CMSC images we
used were produced and released by third parties for bias research
under a CC~BY-NC-ND~4.0 licence; we use them unmodified, only as test
inputs, and do not redistribute them: the artifact contains the selection scripts
only. The four pairings we selected encode specific
stereotypes about Black and Middle Eastern people; selecting them was
necessary to construct positive test inputs, but our results should not
be read as evidence about fairness detection for other groups or other
forms of misrepresentation (e.g., disability, religion, socioeconomic
status). The authors selected the pairings informally and no one from the affected communities
was involved. This is a first scan with automated judges; studies with
users are planned for a subsequent study, and we name the absence of
community input as a limitation. No human participants were involved.

\section{Conclusion}

We defined and validated six quality properties for image-based educational test items and evaluated two production VLM judges across 68,868 judgments on 1,940 ScienceQA items. On unmodified items, false positive rates were low for technical, presentation, and fairness properties, but 15--23\% for Functional Relevance. Under metamorphic fault injection, targeted recall ranged from 0.51 (rotation) to 0.90 (blur), with F1 between 0.68 and 0.94, revealing that oblique rotation detection is driven by canvas border artefacts rather than image orientation, and that single mutations frequently cause collateral failures across semantically coupled properties. Combined-property prompting reduced evaluation costs 2.3-fold with only a 1.6-percentage-point drop in recall compared to single-property prompting. Finally, Fair Representation produced no false positives on unmodified items (precision 1.00) but a recall of only 0.23 on stereotype-tagged portraits (F1 0.37--0.38), with 94\% of true positives driven by weapon depictions—highlighting the need for counterfactual object controls in fairness testing. Future work will incorporate race-swapped counterfactual baselines, human-labeled collateral subsets, and cross-provider VLM evaluations.

\section*{Data Availability}
\label{sec:availability}
The harness, operators, prompts, and analysis scripts are available at
\url{https://anonymous.4open.science/r/fair-judges-artifact-645E/}. Judge responses and derived tables are
included. ScienceQA is publicly available~\cite{lu2022learn};
CMSC images must be obtained from the original release~\cite{cheng2025social}.

\bibliographystyle{IEEEtran}
\bibliography{seis_references}

\end{document}